\documentclass{article}

\usepackage[eandd,final]{neurips_2026}

\usepackage[utf8]{inputenc}
\usepackage[T1]{fontenc}
\usepackage{hyperref}
\usepackage{url}
\usepackage{booktabs}
\usepackage{tabularx}
\usepackage{amsmath}
\usepackage{amsfonts}
\usepackage{amssymb}
\usepackage{nicefrac}
\usepackage{microtype}
\usepackage{xcolor}
\usepackage{graphicx}
\usepackage{multirow}
\usepackage{caption}
\usepackage{subcaption}
\usepackage{float}
\usepackage{makecell}

\newcommand{\system}{\textsc{SynthDocQA}}

\title{SynthDocQA: Infinite Ground Truth\\for File-Grounded Enterprise LLM Evaluation}

\author{%
	Arijit Banerjee\thanks{Corresponding author.}\quad
	Anush Sankaran\quad
	Tanujay Saha\quad
	Pamela Bhattacharya\thanks{Work done while at Microsoft.}\\
	Microsoft\\
	\texttt{\{aribanerjee,asankaran,tanujaysaha\}@microsoft.com}
}

\begin{document}
	
	\maketitle
	
	% Camera-ready limit: 10 content pages, excluding the back matter below.
	\begin{abstract}
		Static PDF question-answering benchmarks that measure an LLM's capability 
		to understand enterprise documents have a shelf life.
		Once released, they are memorized, leaked into training data, become stale, and over-fit within a
		release cycle. Our research aims to stop shipping one more static
		corpus and ship the benchmark generator instead. In this paper, we introduce \system{}, a reproducible
		pipeline that generates synthetic, enterprise-style PDF benchmarks on-the-fly.
		In our approach, a document intermediate representation (IR)
		factorizes each document into five independent axes, enabling
		controllable generation of diverse and structurally complex content.
		To approximate enterprise appearance, we combine layout templates distilled from 201,834 real enterprise PDF document pages with a 15-stage physical perturbation model.
		Using \system{}, we provide a reference benchmarking dataset: 100 PDF documents, 2{,}451 pages, and
		9{,}798 QA records across 41 enterprise domains, produced without any
		human annotation effort. The same corpus can be used to evaluate three different research problems: (i)~document QA for LLMs and VLMs,
		(ii)~PDF parser fidelity, and (iii)~intrinsic dataset quality.
		Across 14 models with multi-judge scoring, the best reported mean QA accuracy is 55.4\% with
		ground-truth Markdown as input and 56.8\% with rendered PDFs as input,
		distinguishing reasoning over structured text from end-to-end document
		understanding. When this snapshot saturates, the next harder slice is
		one configuration change away.
	\end{abstract}
	\section{Introduction}
	\label{sec:intro}
	
	Document question-answering (QA) is the default interface through which production LLMs read
	enterprise files: financial reports for analyst copilots, contracts for
	legal review, scanned forms for back-office automation. The public PDF QA benchmarks against which we
	evaluate these enterprise LLMs are skewed towards Wikipedia exports, academic papers, and single-page
	receipts. They are manually annotated and are both cleaner and shorter than realistic enterprise documents. The gap between what we ship in production and what we measure is not closing.
	Existing PDF QA benchmarks
	\cite{mathew2021docvqa,tito2023mpdocvqa,ma2024mmlongbench,ding2024synthdoc}
	share three problems. \emph{(i) Narrow diversity}: highly limited types of page roles (KPI dashboards, multi-page registers, approval
	stamps, brand bars, bleed-through)
	and industry domains, \emph{(ii) Saturation}: a static set,
	once released, is memorized by LLM models in the next training run; within a release
	cycle the leaderboard top collapses into a tie. \emph{(iii) Lack of enterprise
		realism}: the quality gap between evaluation datasets and what is observed in usage, for example, a 90-page
	filing with the answer in a footnote on page 73, a contract scanned twice
	through a low-end multi-function printer, a table with merged headers and inconsistent
	number formats 
	
	The fix is structural, not incrementally providing yet another dataset. Releasing one more curated
	corpus inherits all three failure modes. We release a  \emph{synthetic benchmark generator}
	instead. Given an integer seed $\eta$ and the document \text{IR} (topic mix, artifact composition, visual style, page count, degradation profile), the benchmark of rendered PDF dataset $\mathcal{D}$ with grounded QA corpus $\mathcal{Q}$ becomes a function $f(\eta, \text{IR}) \to
	(\mathcal{D}, \mathcal{Q})$ rather than a zip file. Dataset difficulty is a
	knob the community can turn rather than a property fixed at publication
	time. The reference dataset we ship is one snapshot; the generator is the
	contribution we expect to outlive it. An additional consequence of going generative is that the same corpus carries
	more than one evaluation. We
	exploit this on a single \system{} corpus: (i) document QA across
	frontier LLMs/VLMs at a specific artifact, span, page, and document reasoning levels;
	(ii) PDF parser extraction fidelity, scored both intrinsically (TEDS,
	edit distance, layout F1) and extrinsically through the downstream QA
	accuracy of a fixed reader fed each parser's output;
	(iii) PDF dataset quality through enterprise-classifier recall against real-document references
	and kernel-dependent Vendi diversity within the snapshot, together with a
	cross-generator realism test. These evaluations are related, and hence it is valuable to measure them together to confidently measure the behaviour of an enterprise LLM model.
	
	\subsection*{Research Contributions}
	\begin{enumerate}
		\item \textbf{A generative formulation that retires the saturation
			problem.} We introduce a Document Intermediate Representation (IR) that factorizes each document into five independent axes, enabling controllable generation of diverse and structurally complex content.
		
		\item \textbf{A grounded-by-construction pipeline with
			enterprise-inspired appearance:} Every QA assertion is derived from the
		same structured record that populated the artifact, eliminating the
		label-hallucination risk of post-hoc image inspection. A library of
		10{,}000 page templates distilled from 201{,}834 real enterprise
		pages, paired with a 15-stage physical degradation to address the visual realism.
		
		\item \textbf{A unified evaluation protocol that surfaces diversity blind spots:} The same
		corpus drives QA, parser-fidelity, and intrinsic-quality
		evaluations on a single artifact, exposing per-element-type and
		per-recipe gaps that aggregate scores hide. We release a snapshot
		(100 documents, 2{,}451 pages, 9{,}798 QA records and assertions, 41
		domains) and report empirical results across four different PDF parsers and 14 different LLM models.
	\end{enumerate}

	% -----------------------------------------------------------------------
	\section{Related work}
	\label{sec:literature}
	
	\paragraph{Document QA benchmarks.}
	Real-document QA has converged on a handful of fixed, hand-annotated
	sets. DocVQA~\cite{mathew2021docvqa} and InfographicVQA~\cite{mathew2022infographicvqa}
	established single-page extraction; MP-DocVQA~\cite{tito2023mpdocvqa},
	DUDE~\cite{vandelandeghem2023dude}, SlideVQA~\cite{tanaka2023slidevqa},
	and VisualMRC~\cite{tanaka2021visualmrc} extended the task to multi-page
	and multi-modal evidence; ChartQA~\cite{masry2022chartqa} and
	CharXiv~\cite{wang2024charxiv} target chart reasoning; MMLongBench-Doc
	\cite{ma2024mmlongbench} pushes context length and reports that frontier
	models still fail on cross-page synthesis. Form, receipt, and KIE
	benchmarks (FUNSD~\cite{jaume2019funsd}, SROIE~\cite{huang2019sroie},
	CORD~\cite{park2019cord}, DocILE~\cite{simsa2023docile}) cover narrow
	extraction. DUE~\cite{borchmann2021due} unifies several of these for
	multi-task evaluation. Every entry above is finite, costly to extend, and
	silent on physical degradation.
	
	\paragraph{Synthetic document generation.}
	Pipelines such as DocCreator~\cite{journet2017doccreator},
	Genalog~\cite{gupte2021genalog}, and Augraphy~\cite{groleau2023augraphy}
	synthesize and augment images for OCR training but not grounded QA. SynthText
	\cite{gupta2016synthtext} and SynthDoG (used to train Donut)
	\cite{kim2022donut} target scene-text and OCR-free recognition.
	SynthDoc~\cite{ding2024synthdoc} and DocLayout-YOLO/DocSynth-300K
	\cite{zhao2024doclayout} target layout detection without QA.
	FlexDoc~\cite{dua2025flexdoc} parameterizes multilingual page sampling.
	Layout-generative work explores GAN
	\cite{biswas2021docsynth,biswas2024docsynthv2} and diffusion
	\cite{he2023diffusionlayout,zhang2023layoutdiffusion} priors,
	SynthTabNet~\cite{nassar2022tableformer} synthesizes tables, and
	PubLayNet~\cite{zhong2019publaynet}, DocLayNet~\cite{pfitzmann2022doclaynet},
	and DocBank~\cite{li2020docbank} weakly supervise layout from public
	PDFs. CoSyn~\cite{yang2024cosyn} is the closest prior work---400K images
	with QA generated post-hoc by inspecting rendered pages---but produces
	flat single-page renders without physical degradation, and inherits the
	label-hallucination risk.
	
	\paragraph{Parser, layout, and OCR benchmarks.}
	Bast and Korzen~\cite{bast2017benchmark} laid the methodology for
	PDF-extraction evaluation; OmniDocBench~\cite{ouyang2024omnidocbench},
	READoc~\cite{readoc2024}, and the multi-tool comparison of
	Meuschke et al.~\cite{meuschke2023benchmark} extend it across diverse
	domains. Modern parsers we evaluate include
	Docling~\cite{auer2024docling}, Nougat~\cite{blecher2024nougat}, and the
	table-recognition stack of PubTabNet~\cite{zhong2020pubtabnet} and
	TableFormer~\cite{nassar2022tableformer}.
	RoDLA~\cite{chen2024rodla} measures layout-analysis robustness under
	degradation, and the OCR-evaluation survey of
	Neudecker et al.~\cite{neudecker2021ocrsurvey} catalogues the metric
	fragmentation that motivates our protocol-agnostic design.
	
	\paragraph{Document understanding, RAG, and generation metrics.}
	LayoutLMv3~\cite{huang2022layoutlmv3}, DocLLM~\cite{wang2024docllm}, and
	Qwen2-VL~\cite{wang2024qwen2vl} are representative of systems
	\system{} is built to evaluate; FRAMES~\cite{krishna2025frames} and
	RAGBench~\cite{friel2024ragbench} expose retrieval--reasoning gaps
	that motivate provenance-linked ground truth. For synthetic-data
	quality, FID~\cite{heusel2017fid}, improved Precision/Recall
	\cite{kynkaanniemi2019pr}, sample-level
	authenticity~\cite{alaa2022authenticity}, and Vendi
	\cite{friedman2023vendi} provide complementary fidelity and diversity
	signals; we adopt Vendi for diversity (Section~\ref{sec:quality}).

	% Table~\ref{tab:datasets} compares \system{} to fifteen prior corpora
	% along nine axes that matter for shelf-life: scale, multi-page support,
	% layout source, physical degradation, grounding provenance, QA support,
	% regeneration, and license/privacy. No prior entry combines visually
	% realistic enterprise documents, ground truth co-generated with content
	% at multiple reasoning granularities, physical-degradation control, and
	% parametric regeneration. \system{} closes that gap.
	
	\begin{table*}[t]
		\caption{\textbf{Comparison of document corpora and benchmarks.}
			\emph{Layout}: real (R), synthesized (S), template-based (T).
			\emph{Degrad.}: scan/photographic noise simulation.
			\emph{Grounding}: how QA/labels are produced (manual, expert,
			post-hoc image inspection, or co-generated with content).
			\emph{QA}: extractive (E), abstractive (A), grounded with provenance
			(G), or none ($-$).
			\emph{Regen.}: parametric regeneration with new seeds.
			\emph{Lic./Priv.}: free of personally identifiable enterprise content.}
		\label{tab:datasets}
		\centering
		\footnotesize
		\setlength{\tabcolsep}{2.5pt}
		\begin{tabularx}{\linewidth}{@{}>{\raggedright\arraybackslash}p{0.25\linewidth} >{\raggedleft\arraybackslash}X c c c c c c c@{}}
			\toprule
			\textbf{Dataset} & \textbf{Scale} & \textbf{Multi-pg} &
			\textbf{Layout} & \textbf{Degrad.} & \textbf{Grounding} & \textbf{QA}
			& \textbf{Regen.} & \textbf{Lic./Priv.} \\
			\midrule
			DocVQA~\cite{mathew2021docvqa}             & 12.7K img / 50K Q   & \texttimes & R & \checkmark & manual    & E    & \texttimes & \texttimes \\
			InfographicVQA~\cite{mathew2022infographicvqa} & 5K img / 30K Q   & \texttimes & R & \texttimes & manual    & E/A  & \texttimes & \texttimes \\
			MP-DocVQA~\cite{tito2023mpdocvqa}          & 48K pp / 46K Q      & \checkmark & R & \checkmark & manual    & E    & \texttimes & \texttimes \\
			DUDE~\cite{vandelandeghem2023dude}         & 5K doc / 40K Q      & \checkmark & R & \checkmark & manual    & E/A  & \texttimes & \texttimes \\
			SlideVQA~\cite{tanaka2023slidevqa}         & 52K sl / 14.5K Q    & \checkmark & R & \texttimes & manual    & E/A  & \texttimes & \texttimes \\
			VisualMRC~\cite{tanaka2021visualmrc}       & 10K img / 30K Q     & \texttimes & R & \texttimes & manual    & A    & \texttimes & \texttimes \\
			MMLongBench-Doc~\cite{ma2024mmlongbench}   & 135 doc / 1{,}091 Q & \checkmark & R & \texttimes & expert    & E/A  & \texttimes & \texttimes \\
			ChartQA~\cite{masry2022chartqa}            & 23K Q (chart)       & \texttimes & R & \texttimes & man.+gen  & E/A  & \texttimes & \checkmark \\
			CharXiv~\cite{wang2024charxiv}             & 2{,}323 charts      & \texttimes & R & \texttimes & expert    & E/A  & \texttimes & \checkmark \\
			DocILE~\cite{simsa2023docile}              & 6.7K + 100K syn     & \checkmark & R+S & \texttimes & manual & KIE  & partial    & \checkmark \\
			\midrule
			SynthText~\cite{gupta2016synthtext}        & 800K img            & \texttimes & S & \checkmark & co-gen    & $-$  & \checkmark & \checkmark \\
			SynthDoG (Donut)~\cite{kim2022donut}       & ${\sim}$0.5M img    & \texttimes & S & \checkmark & co-gen    & $-$  & \checkmark & \checkmark \\
			SynthDoc~\cite{ding2024synthdoc}           & ${\sim}$5M img      & \texttimes & S & \texttimes & co-gen    & $-$  & \checkmark & \checkmark \\
			DocSynth-300K~\cite{zhao2024doclayout}     & 300K pp             & \texttimes & S & \texttimes & co-gen    & $-$  & \checkmark & \checkmark \\
			CoSyn~\cite{yang2024cosyn}                 & 400K img / QA       & \texttimes & S & \texttimes & post-hoc  & E/A  & partial    & \checkmark \\
			FlexDoc~\cite{dua2025flexdoc}              & param.\ multi-ling. & \checkmark & T & \checkmark & co-gen    & $-$  & \checkmark & \checkmark \\
			\midrule
			\textbf{\system{} (ours)} & \textbf{$\infty$} (100 doc / 9.8K Q here)
			& \checkmark & T+S & \checkmark & \textbf{co-gen} & \textbf{E/A/G} & \checkmark & \checkmark \\
			\bottomrule
		\end{tabularx}
	\end{table*}
	
	% -----------------------------------------------------------------------
	\section{Method}
	\label{sec:approach}
	
\begin{figure*}[t]
		\centering
		\includegraphics[width=\textwidth]{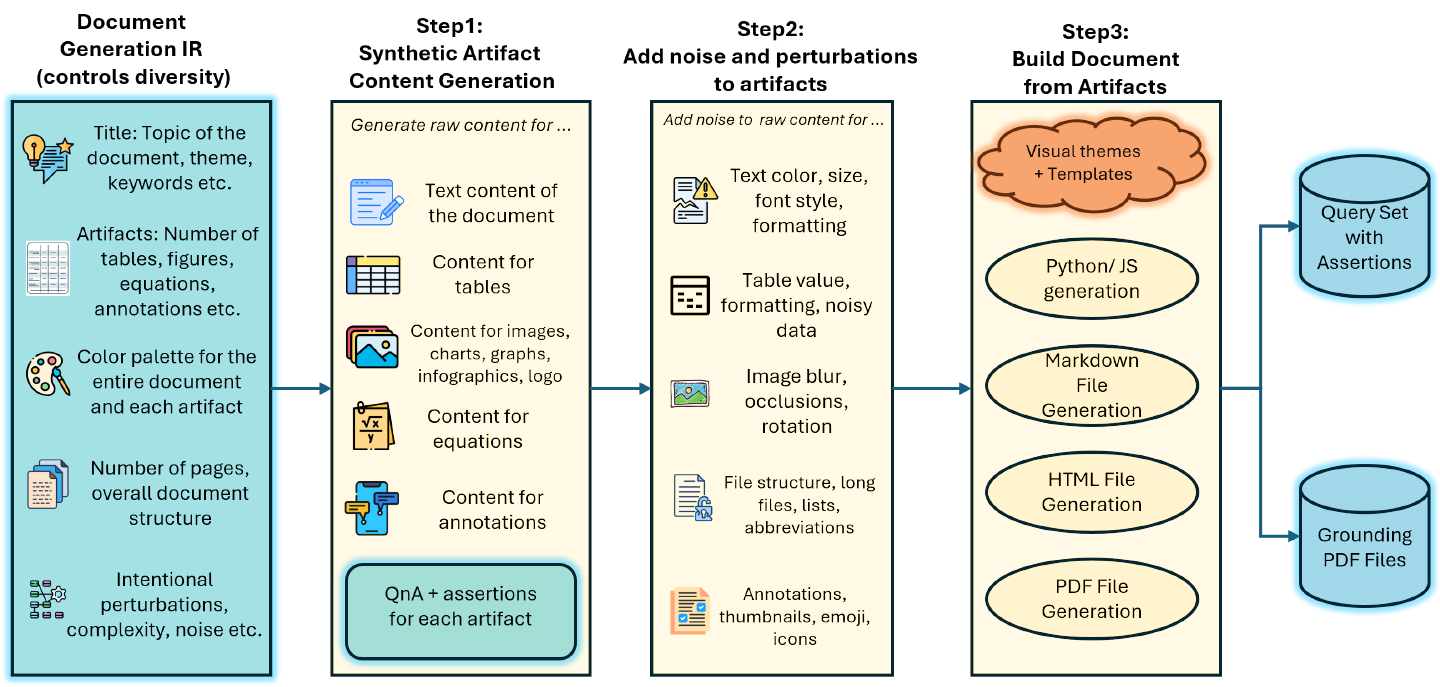}
		\caption{\textbf{\system{} architecture.} A structurally random IR sample is generated per document. Four pipeline stages follow: (1) artifact content synthesis with
			structured ground-truth records and \emph{co-generated} QA; (2) text/table/image perturbation; (3) document construction using a 10,000 visual template library ; (4) export of grounded QA at three reasoning levels.}
		\label{fig:architecture}
	\end{figure*}

	\system{} is a generator, not a dataset. The reference corpus
	(Section~\ref{sec:dataset}) is one snapshot of what it produces. We
	describe the design properties (\S\ref{sec:approach:design}), the IR
	that makes the generator a generator (\S\ref{sec:approach:ir}), the
	four-stage pipeline (\S\ref{sec:approach:stages}), the difficulty knobs
	(\S\ref{sec:approach:knobs}), and the template library
	(\S\ref{sec:approach:templates}). Figure~\ref{fig:architecture} gives a
	single-glance overview.
	
	\subsection{Design properties}
	\label{sec:approach:design}
	
	Let $\mathcal{D} = \{(d_i, \mathcal{Q}_i)\}_{i=1}^{N}$, with $d_i$ a
	multi-page PDF and
	$\mathcal{Q}_i = \{(q_j, a_j, e_j)\}_{j=1}^{M_i}$ a set of QA triples
	with evidence tuples
	$e_j = (\text{page}, \text{element}, \text{variable})$.
	Every generated $\mathcal{D}$ satisfies:
	\textbf{(a) Visual fidelity} --- $d_i$ is consistent with real
	enterprise PDFs across industries, page roles, and acquisition
	conditions, so the benchmark surfaces the failure modes production
	parsers and VLMs actually exhibit.
	\textbf{(b) Semantic coherence} --- content within $d_i$ is
	topic-consistent across pages, so models cannot exploit surface
	incoherence.
	\textbf{(c) Groundedness by construction} --- every $a_j$ is derived
	analytically from the same structured artifact that populated the page,
	with exact provenance $e_j$. Label hallucination is ruled out at
	construction time, not measured post-hoc.
	
	\subsection{Document generation IR}
	\label{sec:approach:ir}
	
	The IR for document $i$ is the tuple
	\begin{equation}
		\omega_i = (\tau_i,\ \mathbf{A}_i,\ \mathbf{c}_i,\ P_i,\ \boldsymbol{\pi}_i),
		\label{eq:ir}
	\end{equation}
	where $\tau_i$ is a topic from a 50-domain enterprise taxonomy,
	$\mathbf{A}_i$ an artifact schedule (counts of tables, charts, text
	blocks, annotations), $\mathbf{c}_i$ a brand/colour palette, $P_i$ the
	target page count, and $\boldsymbol{\pi}_i$ a per-type perturbation
	profile. Each field is independently sampleable, so altering $\boldsymbol{\pi}$
	for noise leaves the others fixed. The schedule is governed by a
	\emph{layout recipe}
	$r = (p_\text{text}, p_\text{table}, p_\text{image}, p_\text{annot})$
	on the simplex; the same generator produces \texttt{text\_heavy},
	\texttt{data\_focused}, \texttt{visual\_heavy}, or
	\texttt{mixed\_document} corpora without code changes.
	% The cross-product
	% of 24 recipes $\times$ 41 topics $\times$ variable element counts
	% $\times$ perturbation profiles $\times$ rendering options spans
	% $4.7 \times 10^{9}$ unique configurations.
	
	% \paragraph{Hierarchical fork-RNG.}
	% A root generator $G_0 = \text{RNG}(\eta)$ is forked per document and per
	% section, $G_i = \text{fork}(G_0, \texttt{"doc\_}i\texttt{"})$,
	% $G_{ij} = \text{fork}(G_i, \texttt{"section\_}j\texttt{"})$, where
	% $\text{fork}$ derives the child state by SHA-256 hashing the parent
	% state with a salt. The hash tree gives statistical independence across
	% dimensions while keeping the entire corpus an exact function of $\eta$.
	% A reviewer with our seed and config recovers byte-equivalent PDFs and QA
	% files; a researcher with the seed but a perturbed config isolates the
	% contribution of that single axis.
	
	\subsection{Pipeline}
	\label{sec:approach:stages}
	
	A sample of the IR drives four stages.
	\textbf{(1) Artifact synthesis, content-first.}
	For each artifact in $\mathbf{A}$ we generate raw content with up to
	twelve concurrent LLM calls; \emph{all structured data and the
		corresponding QA candidates are produced before any rendering takes
		place}, which is what makes P3 hold. Tables come from rule-based
	generators for domain schemas (financial summaries, inventory lists,
	headcount) and an LLM generator returning
	\texttt{\{"headers","rows"\}} JSON; the record stored with each artifact
	holds the cell schema plus analytically-derived aggregates (column
	totals, period deltas, extrema), so QA can ask quantitative questions
	and verify without re-reading the page. Charts are specified
	declaratively (type, axes, series) and rendered deterministically.
	Annotations cover highlights, callouts, sticky notes, and approval
	stamps drawn from
	\{APPROVED, REVIEWED, CERTIFIED, QC PASS, CONFIDENTIAL, DRAFT, FINAL\}.
	\textbf{(2) Perturbation.}
	$\boldsymbol{\pi}$ is applied per artifact, leaving the ground truth
	intact: text-level (typos, abbreviations, Unicode punctuation,
	date-format), table-level (column reordering, split cells, merged
	headers, inconsistent numbers, missing entries), and image-level
	(blur, rotation in $[-5^\circ, +5^\circ]$, contrast, watermark,
	occlusion). For documents that should look scanned, a 15-stage physical
	degradation pipeline runs on affine and per-pixel operations only (no
	learned components): fibre/toner/paper texture, channel shift, tonal
	non-linearity, lamp fall-off, fold marks, lid shadow, bleed-through,
	perspective skew, dust, JPEG cycling, contrast reduction, CCD noise.
	Five calibrated tiers (pristine $\to$ poor) form a single monotonic
	visual-difficulty axis.
	\textbf{(3) Document construction.}
	For each $v_j$ we issue a lightweight LLM call producing a
	layout-focused description $\delta_j$ (no content values), embed it with
	the CLIP text encoder, and retrieve the nearest template under cosine
	similarity from a FAISS index over $\mathcal{T}$. This binds dense KPI
	tables to dashboard templates, long prose to editorial layouts, and
	stamped forms to form templates without losing content--layout
	alignment. Jinja2 placeholders in $t^*_j$ are mapped to fields from
	$v_j$; unmapped variables are filled from curated synthetic pools. The
	composed HTML is rendered to PDF by a prioritised three-backend stack
	(ReportLab Platypus, WeasyPrint, xhtml2pdf with sanitiser fallback);
	page failures degrade to a skip rather than a corpus-wide abort.
	\textbf{(4) Grounded QA export.}
	Queries are organised along a three-level taxonomy --- \emph{span}
	(single cell or text span; precise retrieval), \emph{page} (co-located
	elements; local multi-element reasoning), \emph{document} (cross-page
	aggregation; long-context). Each record is a five-tuple
	$(\text{query}, \text{assertion}, \text{level}, \text{metric}, \text{evidence})$
	with $\text{metric} \in \{\text{exact}, \text{contains}, \text{numeric}, \text{semantic}\}$
	and $\text{evidence} = (\text{page}, \text{element}, \text{variable})$.
	
	\subsection{Difficulty knobs}
	\label{sec:approach:knobs}
	
	A static benchmark stops separating models the moment its difficulty is
	exceeded. Because every diversity axis in \system{} is a typed field on
	the IR, we re-aim the generator at the next harder slice by editing a
	config rather than rewriting code. The five exposed knobs are:
	\emph{layout recipe} (element-mix sensitivity),
	\emph{scan quality tier} ($\boldsymbol{\pi}_\text{img}$; visual
	robustness, parser OCR),
	\emph{page-count range} ($P$; long-context reasoning),
	\emph{topic taxonomy slice} ($\tau$; OOD behaviour), and
	\emph{QA level mix} (S/P/D; reasoning depth).
	% Section~\ref{sec:benchmark} verifies that varying each one produces
	% measurable shifts in model accuracy --- they are real difficulty
	% controls, not cosmetic.
	
	\subsection{Template library}
	\label{sec:approach:templates}
	
	$\mathcal{T}$ is built once and reused. We collect ${\approx}200$K
	enterprise page images from pdfQA-Benchmark~\cite{schimanski2026pdfqa} and OmniDocBench~\cite{ouyang2024omnidocbench}
	at 144 DPI; which are embedded with CLIP ViT-B/32~\cite{radford2021learning} and
	clustered by mini-batch K-Means ($k{=}10{,}000$). The centroid-nearest
	member of each cluster is retained and converted into a Jinja2/HTML
	template along two paths: \emph{spec-driven} samples a TemplateSpec from
	a 9-dimensional design space (industry, page role, layout philosophy,
	palette, typography, visual elements, density, motif, design direction)
	and asks a VLM to emit the template; \emph{vision-driven} feeds the
	representative page itself and asks for a Jinja2 reproduction with
	\texttt{\{\{variable\}\}} placeholders. Both paths are constrained to
	PDF-compatible primitives (fixed canvas, px/\% units, system fonts,
	explicit dimensions).
	% so the Stage-3 backend stack renders robustly.
	\section{Reference corpus}
	\label{sec:dataset}
	
\begin{figure}[t]
		\centering
		\begin{subfigure}[t]{0.48\linewidth}
			\includegraphics[width=\linewidth]{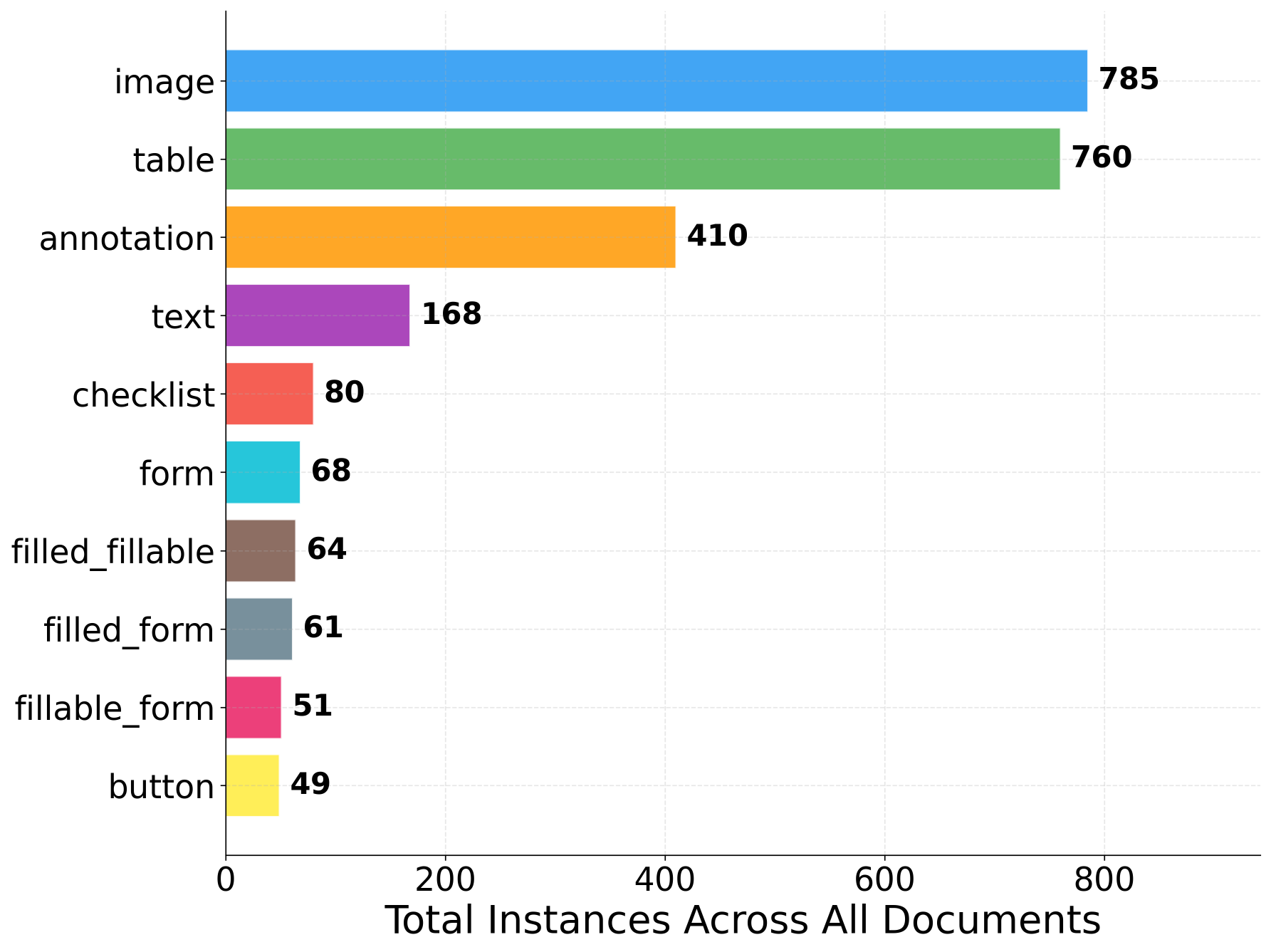 }
			\caption{Distribution of different types of artifacts}
			\label{fig:qa_coverage}
		\end{subfigure}\hfill
		\begin{subfigure}[t]{0.48\linewidth}
			\includegraphics[width=\linewidth]{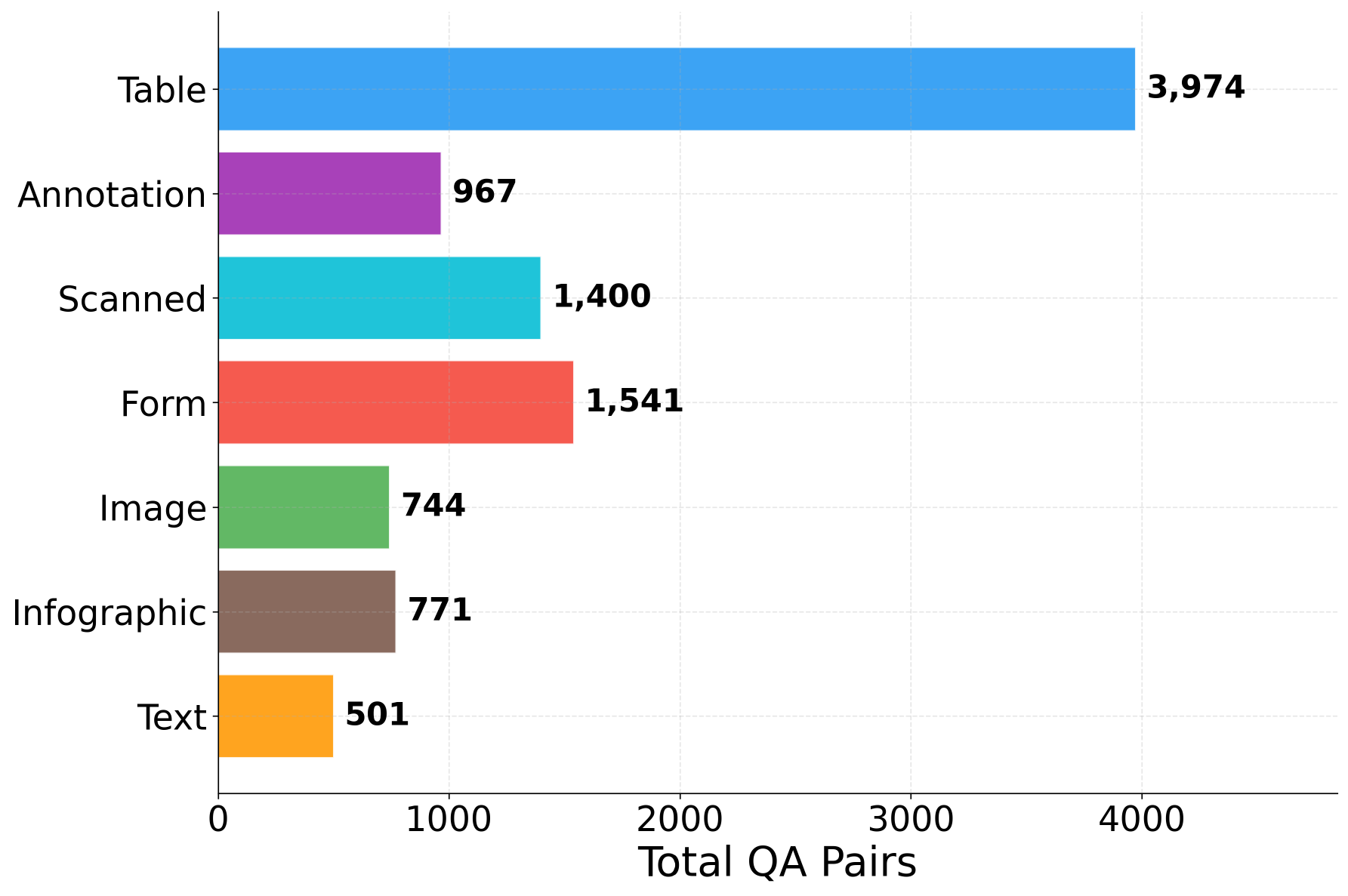}
			\caption{QA-pair distribution grouped by artifact type}
			\label{fig:qa_density}
		\end{subfigure}
		
		\caption{Distribution of different artifact types and QA pairs across all documents.}
		\label{fig:artifact_qa_scaling}
	\end{figure}

	Using our proposed \system{}, we generate a
	reference benchmark dataset (see Table~\ref{tab:datasets} for positioning
	against prior corpora): 100 documents, 2{,}451
	pages, 9{,}798 question--document QA records (9{,}613 distinct question texts),
	9{,}798 evaluation assertions, and 41 enterprise topics.
	Figure~\ref{fig:artifact_qa_scaling} shows the corpus footprint at a glance.
	
	\paragraph{Data and code.}
	\href{https://huggingface.co/datasets/microsoft/SynthDocQA}{Dataset and manifests}
	(Microsoft; CDLA-Permissive-2.0);
	\href{https://github.com/microsoft/SynthDocQA}{source-code URL}.
	
	% \begin{figure*}[t]
		%   \centering
		%   \begin{subfigure}[t]{0.48\textwidth}
			%     \includegraphics[width=\linewidth]{figures/fig01_overview.png}
			%     \caption{Corpus footprint: top-level metrics (left) and total
				%     element instances by type (right).}
			%     \label{fig:overview}
			%   \end{subfigure}\hfill
		%   \begin{subfigure}[t]{0.48\textwidth}
			%     \includegraphics[width=\linewidth]{figures/fig04_section_structure.png}
			%     \caption{Section-level structure: distribution of section types
				%     across documents and their positional ordering.}
			%     \label{fig:structure}
			%   \end{subfigure}\\[0.6em]
		%   \begin{subfigure}[t]{0.48\textwidth}
			%     \includegraphics[width=\linewidth]{figures/fig05_recipe_distribution.png}
			%     \caption{Recipe-level analysis across 24 assembly recipes: document
				%     counts, page-count distributions, and mean element counts per recipe.}
			%     \label{fig:recipe}
			%   \end{subfigure}\hfill
		%   \begin{subfigure}[t]{0.48\textwidth}
			%     \includegraphics[width=\linewidth]{figures/fig21_qa_by_element_type.png}
			%     \caption{QA-pair distribution by element type. Tables and text
				%     dominate; forms, scans, and infographics provide targeted slices.}
			%     \label{fig:qa_element}
			%   \end{subfigure}
		%   \caption{\textbf{Reference corpus at a glance.} Top: dataset
			%   footprint and per-document section structure. Bottom: how the 24
			%   assembly recipes shape both structural mix and QA distribution.}
		%   \label{fig:corpus_panel}
		% \end{figure*}
	
	The corpus contains 760 table instances, 785 figure/chart instances, and
	168 long-form text sections, plus six form subtypes, five scanned
	artifact subtypes, and eight infographic subtypes. Content composition is
	governed by 24 assembly recipes that define a probability distribution
	over element types: \emph{data-focused} recipes average ${\approx}47$
	tables per document, \emph{visual-heavy} recipes average ${\approx}15$
	figures and one table, and \emph{narrative} recipes average
	${\approx}38$ text blocks. Additionally, by design, QA coverage scales
	near-linearly with document length across all recipes, with text-heavy
	documents reaching ${\approx}230$ QA per document and visual-only
	documents at ${\approx}55$ (their structured ground truth is inherently
	leaner).
	
\begin{figure}[t]
		\centering
		\begin{subfigure}[t]{0.48\linewidth}
			\includegraphics[width=\linewidth]{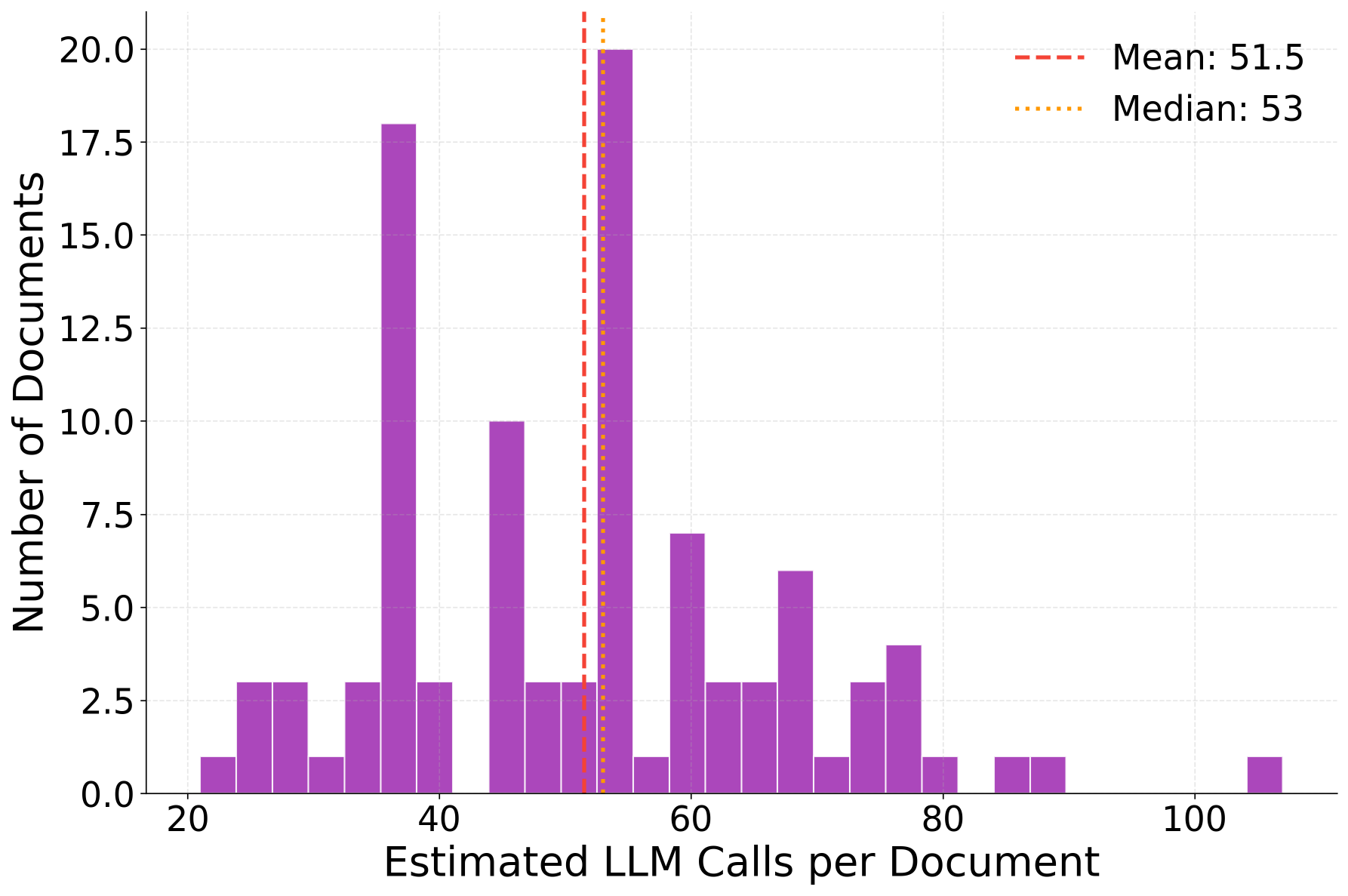}
			\caption{LLM API call distribution across documents}
			\label{fig:llm_calls}
		\end{subfigure}\hfill
		\begin{subfigure}[t]{0.48\linewidth}
			\includegraphics[width=\linewidth]{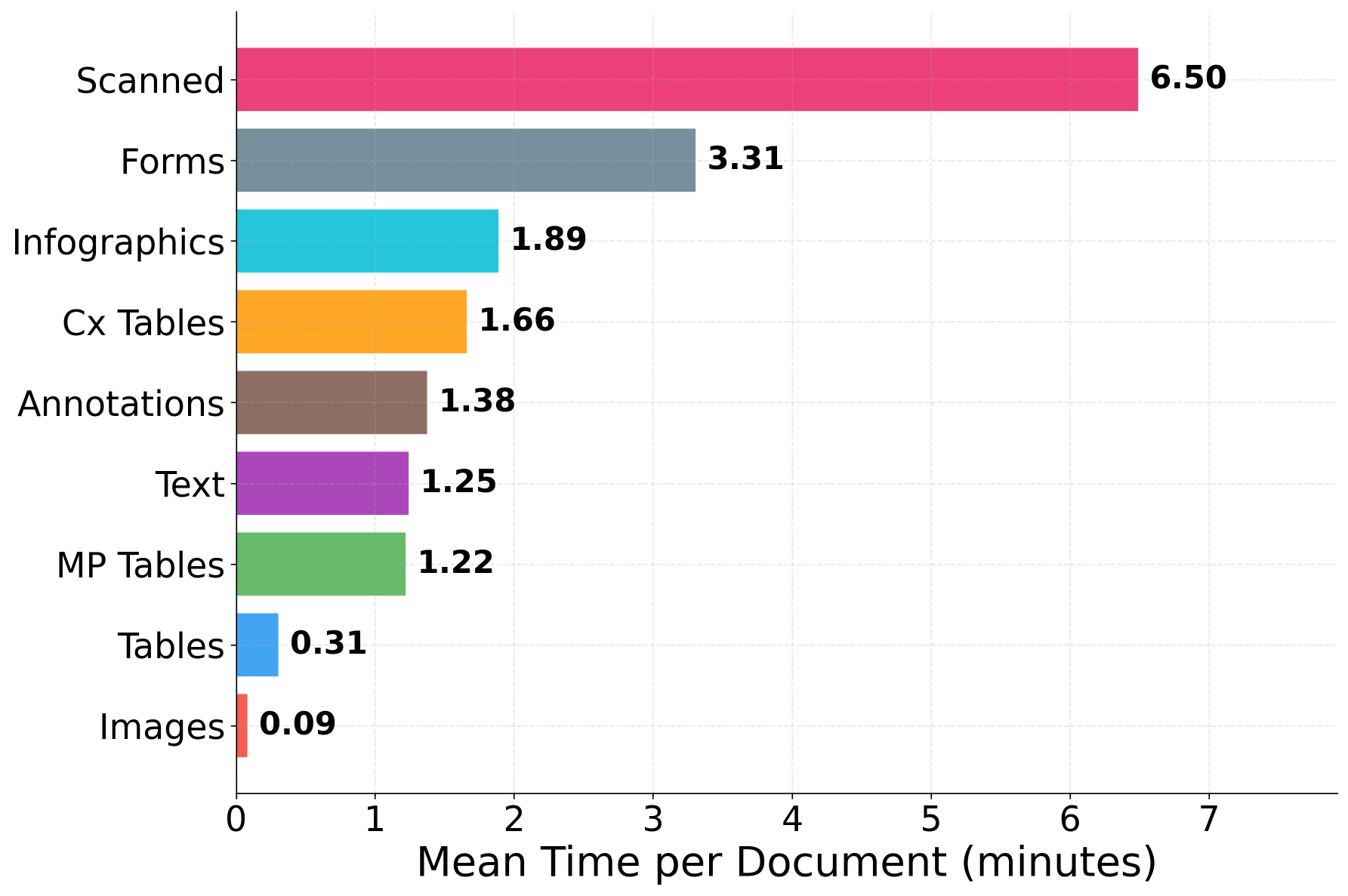}
			\caption{Per-element generation time by content type.}
			\label{fig:gen_time}
		\end{subfigure}
		\caption{\textbf{Generation cost profile.} LLM calls dominate (96\%);
			scanned artifacts and infographics are the cost peaks.}
		\label{fig:cost_panel}
	\end{figure}

	The 100-document corpus generated in 17.5 wall-clock hours (median
	6.6\,min/doc); LLM API calls account for 96\% of cost (mean 51.5
	calls/doc). Figure~\ref{fig:cost_panel} breaks the cost down by phase
	and by element type: scanned artifacts and infographics are the most
	expensive due to multi-stage image processing, while tables and text
	are comparatively cheap, so a text-and-table-heavy regeneration runs at
	roughly $3\times$ the throughput of a visually diverse one. Because the
	pipeline scaling is approximately linear: a 1{,}000-document regeneration produces
	${\approx}96$K QA pairs over ${\approx}24.5$K pages without
	re-annotation.
	
	\section{Dataset quality}
	\label{sec:quality}
	
	We examine corpus quality along three complementary dimensions:
	\textbf{(D1) enterprise characteristics} --- do generated pages occupy the
	visual region of \emph{enterprise} documents (financial reports, audit
	filings, dashboards) rather than the broader space of valid PDFs?
	\textbf{(D2) diversity} --- how varied are the snapshot's structural
	and content features under explicit similarity measures?
	\textbf{(D3) realism} --- do visual cues learned from other synthetic
	document generators also identify our pages as synthetic?
	
	For \textbf{D1} we train a linear probe on frozen CLIP ViT-B/32~\cite{radford2021learning} image
	embeddings: each page is encoded to a 512-d $\ell_2$-normalised vector,
	mean-pooled per document and renormalised, and classified by
	$\ell_2$-regularised logistic regression with class balancing.
	Training pools are drawn at the document level from the real-document
	subset of the pdfQA-Benchmark corpus (84{,}811 pages across 2{,}825
	documents from seven sub-corpora):
	\textbf{enterprise} (1{,}212 docs) comprises corporate financial
	filings (FinQA, FinanceBench) and corporate climate / sustainability
	disclosures (ClimRetrieve, ClimateFinanceBench);
	\textbf{non-enterprise} (1{,}613 docs) comprises Wikipedia articles and
	tables (NaturalQuestions, FeTaQA) and academic-paper tables (PaperTab).
	The classifier labels 81 of the 100 generated documents as enterprise
	documents (81\%). Its score distribution nevertheless differs from
	held-out real-enterprise documents (Kolmogorov--Smirnov $D=0.90$,
	Wasserstein-1 $=0.33$): D1 measures enterprise characteristics, not
	whether documents are distinguishable as synthetic.
	
	For \textbf{D2}, the Vendi Score~\cite{friedman2023vendi} measures
	diversity as an \emph{effective number of distinct documents} under
	a chosen similarity measure. For our 100-document snapshot, it is
	$1$ if all document features are identical and $100$ if every pair
	has zero similarity. Structural features combine 88 numerical
	element counts and fractions with structural TF-IDF; content features
	use 1{,}000-feature TF-IDF over content fields. Each feature block is
	normalized to unit length.
	
	These counts depend on how similarity is
	defined~\cite{nguyen2025similarityentropy}. Gaussian similarity
	decreases with distance between document features; a narrow bandwidth
	makes even moderately different documents appear unrelated. Setting
	similarity to $0.01$ at the mean squared pairwise distance gives
	structural and content scores of $96.16$ and $93.79$. Using a bandwidth
	based on the median distance instead gives $30.89$ and $26.73$,
	respectively.\footnote{For Gaussian (RBF) similarity
		$K_{ij}=\exp(-\|x_i-x_j\|^2/(2\sigma^2))$, the median-based bandwidth
		satisfies $2\sigma^2=\operatorname{median}_{i<j}\|x_i-x_j\|^2$.}
	Cosine similarity compares feature-vector directions without
	a bandwidth parameter~\cite{ospanov2024truncatedvendi}; it gives
	$21.59$ and $52.59$. These are effective
	counts under different similarity rules, not percentages of unique
	documents.
	
	Two checks clarify this interpretation. Increasing the Gaussian
	bandwidth from $0.25$ to $4$ times the median-based value takes both
	scores from approximately $100$ to below $2$ without changing the
	documents. In contrast, adding duplicates changes the corpus:
	replacing $25\%,50\%,75\%$ of documents with exact duplicates reduces
	both scores monotonically at the median-based bandwidth,
	reaching $12.28$ (structural) and $11.55$ (content) at $75\%$
	(200 random trials per replacement rate). The measure therefore
	responds to redundancy, but a high score alone does not establish
	near-complete diversity or coverage of real enterprise documents.
	
	For \textbf{D3}, we test whether a detector trained to recognize other
	generators' synthetic pages also recognizes ours. We train a
	page-level logistic-regression classifier on frozen CLIP ViT-B/32
	embeddings. The reference pools comprise 2{,}037 real enterprise pages
	from ParseBench~\cite{zhang2026parsebench} and 3{,}385 synthetic pages
	from SynthDocBench~\cite{verma2026synthdocbench} and
	PDF-Parse-Bench~\cite{horn2025formulabench,horn2026tablebench}.
	Source PDFs are disjoint across training, calibration,
	and test partitions. On held-out reference pages, the detector achieves
	ROC-AUC $0.9994$ and average precision $0.9997$. Applied without
	retraining to all 2{,}451 pages from 100 held-out \system{} documents,
	its ROC-AUC against held-out real pages falls to $0.542$, close to
	chance. At a synthetic-class probability threshold of $0.5$, it
	classifies more than $90\%$ of \system{} pages as real. Thus, the
	synthetic signatures learned from the reference generators transfer
	poorly to \system{}. This is a cross-generator transfer result, not
	proof of indistinguishability from real enterprise documents or of
	how a detector trained directly on \system{} would perform.
	\section{Benchmarking experiments}
	\label{sec:benchmark}
	
	We use the same \system{} corpus to drive two complementary evaluations
	of enterprise document AI.
	Experiment~1 measures \emph{parsing fidelity}: given a generated PDF
	with known ground truth, how well do PDF parsers recover its structure and content?
	Experiment~2 measures \emph{QA accuracy} under two input conditions:
	ground-truth Markdown, which bypasses extraction, and the rendered PDF,
	which evaluates the document-to-answer pipeline end to end.
	
	\subsection{Experiment 1: PDF parsing fidelity}
	\label{sec:benchmark:parsing}
	
\begin{figure}[t]
		\centering
		\includegraphics[width=0.5\linewidth]{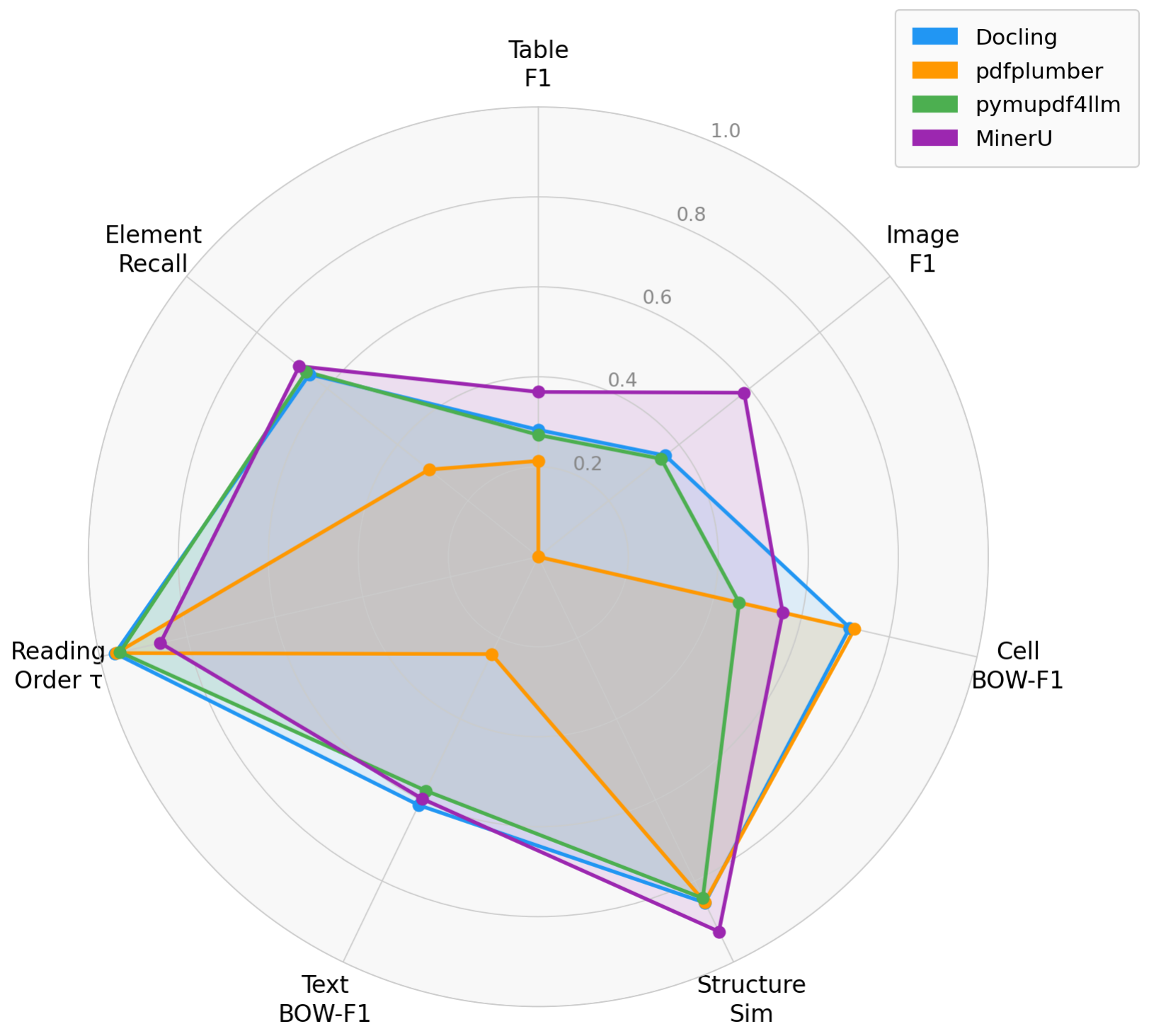}
		\caption{PDF parser comparison on \system{} showing per-metric
			radar plot over the seven $[0,1]$ headline metrics. }
		\label{fig:parser_panel}
	\end{figure}

	We evaluate four representative parsers spanning the design space:
	\textbf{Docling}~\cite{auer2024docling} (ML layout + OCR + in-image OCR),
	\textbf{MinerU}~\cite{wang2024mineru} (multi-modal layout + formula/table
	recognition), \textbf{pdfplumber}~\cite{pdfplumber} (rule-based geometric
	heuristics over PDFMiner), and
	\textbf{PyMuPDF4LLM}~\cite{pymupdf4llm} (MuPDF, no ML, Markdown export)
	on all 100 documents spanning 12 content categories. Extracted elements
	are matched to ground-truth records with the Hungarian algorithm using
	an IoU-weighted column-header similarity score ($\alpha{=}0.7$ overlap,
	$\alpha{=}0.3$ row-count proximity) for tables and IoU${\ge}0.3$ for
	images. We report seven $[0,1]$ headline metrics: Table~F1 and Image~F1
	(detection precision/recall), Cell BOW-F1 (cell-content accuracy on
	matched tables), Structure Similarity (row/column alignment on matched
	tables), Text BOW-F1 (matched text sections), Reading Order $\tau$
	(Kendall's $\tau$ rescaled), and Element Recall (any-quality recovery
	rate over all elements).
	Figure~\ref{fig:parser_panel} visualizes the per-metric profiling of the parsers.
	
	\begin{figure}[tp]
		\centering
		\begin{subfigure}[t]{0.90\linewidth}
			\centering
			\includegraphics[width=\linewidth]{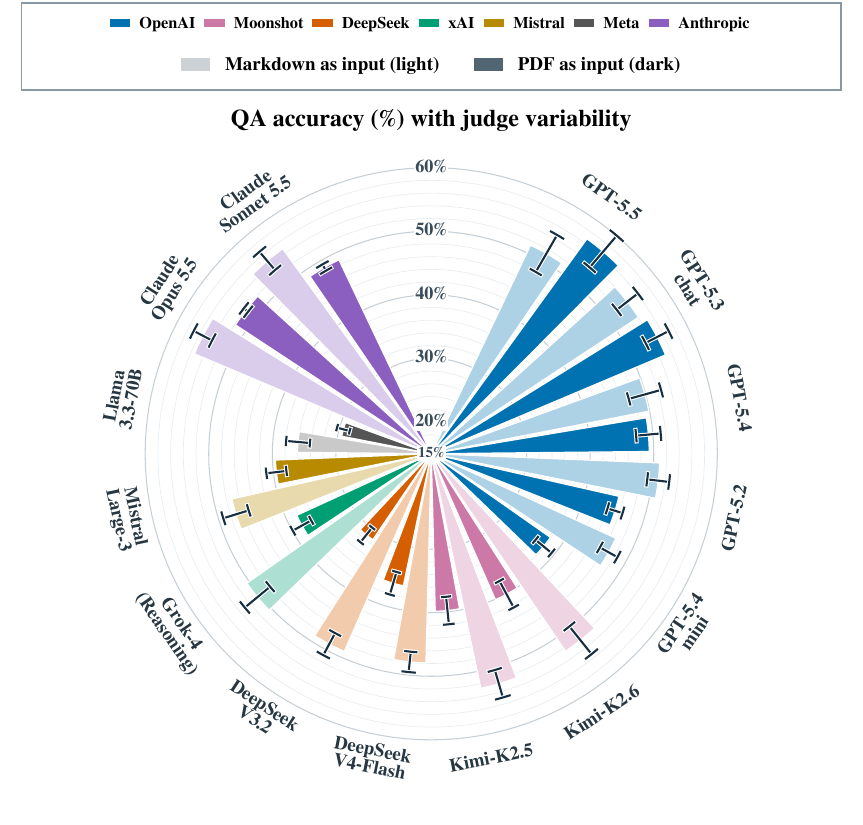}
			\caption{Ground-truth Markdown (light) and rendered PDF (dark)
				for 14 models. Bar endpoints give mean reported accuracy on a
				radial scale starting at 15\%; colour denotes model family.
				Error bars show one population SD across available judges, not
				confidence intervals. Claude PDF scores use strict \textsc{pass}
				accuracy on 505 questions per model; other scores use partial credit.}
			\label{fig:qa_leaderboard}
		\end{subfigure}
		
		\medskip
		\begin{subfigure}[t]{0.90\linewidth}
			\centering
			\includegraphics[width=\linewidth]{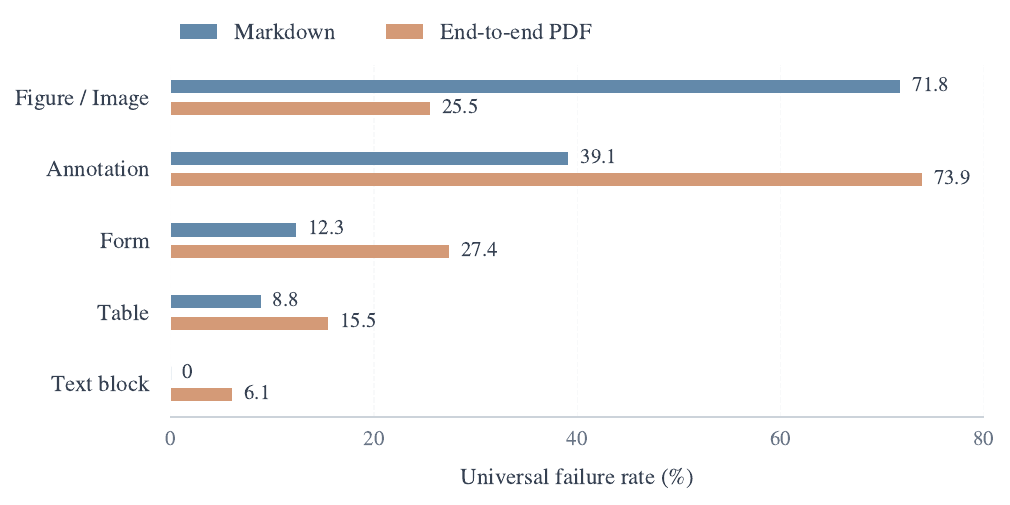}
			\caption{Universal failure rates by element for Markdown and
				end-to-end PDF QA (14 models; GPT-5.4-nano; lower is better).
				A failure requires at least three valid answers, all scored
				\textsc{fail}. Denominators include all questions of each type;
				answer coverage varies by input.}
			\label{fig:qa_failures}
		\end{subfigure}
		\caption{QA accuracy and input-specific element-type failure profiles on \system{}.}
		\label{fig:qa_panel}
	\end{figure}
	
	% \begin{table}[t]
		%   \caption{Parser comparison across 100 documents and 12 content
			%   categories. Higher is better; \textbf{bold} = best per row.
			%   No parser dominates all axes: MinerU leads detection and structure,
			%   Docling leads text and reading order, pdfplumber leads matched-table
			%   cell content, PyMuPDF4LLM leads raw image recall.}
		%   \label{tab:parser_overall}
		%   \centering
		%   \small
		%   \begin{tabular}{lcccc}
			%     \toprule
			%     \textbf{Metric} & \textbf{Docling} & \textbf{pdfplumber} & \textbf{PyMuPDF4LLM} & \textbf{MinerU} \\
			%     \midrule
			%     Table F1            & 0.282          & 0.213          & 0.271          & \textbf{0.366} \\
			%     Image F1            & 0.361          & 0.000          & 0.349          & \textbf{0.585} \\
			%     Cell BOW-F1         & 0.710          & \textbf{0.721} & 0.458          & 0.557 \\
			%     Structure Sim       & 0.854          & 0.852          & 0.842          & \textbf{0.925} \\
			%     Text BOW-F1         & \textbf{0.613} & 0.240          & 0.577          & 0.597 \\
			%     Reading Order $\tau$& \textbf{0.965} & 0.962          & 0.954          & 0.862 \\
			%     Element Recall      & 0.651          & 0.311          & 0.660          & \textbf{0.679} \\
			%     \midrule
			%     \textbf{Mean}       & 0.634          & 0.471          & 0.587          & \textbf{0.653} \\
			%     \bottomrule
			%   \end{tabular}
		% \end{table}
	
	Four findings.
	\emph{(i) MinerU leads overall but no parser dominates.} MinerU posts
	the highest mean (0.653) and wins detection (Table~F1 0.366, Image~F1
	0.585), structure (0.925), and element recall (0.679). Docling is the
	closest competitor (mean 0.634) and wins text extraction (Text BOW-F1
	0.613), reading order ($\tau{=}0.965$), and is the only parser with
	in-image OCR (BOW-F1 0.349) and accurate caption extraction
	(NED 0.051). pdfplumber retains the best matched-table cell content
	(BOW-F1 0.721) and PyMuPDF4LLM achieves perfect image recall (1.000) at
	low precision (0.223). The corpus separates parsers along seven
	independent axes that no single metric can collapse.
	\emph{(ii) Table detection precision is the universal weakest link.}
	All four parsers reach precision in $[0.14, 0.25]$ and over-segment by
	$3$--$5\times$: predicted tables per document average 23--39 against a
	ground-truth average of 7.6. Even MinerU, the strongest detector,
	predicts $31.9$ tables/doc. Downstream filtering of false-positive
	tables would benefit every system.
	\emph{(iii) Image extraction has a $0.00$--$0.59$ F1 spread.}
	pdfplumber cannot extract images at all (F1 $=0$); PyMuPDF4LLM has
	perfect recall but inflates predictions to 67.5 images/doc against a
	GT average of 13.8; MinerU predicts a near-correct 17.2 images/doc and
	is the only parser whose image precision exceeds 0.5. Only Docling and
	MinerU emit captions; only Docling runs OCR inside image regions.
	\emph{(iv) Recipe and document-category knobs produce a
		$0.00$--$0.63$ Table~F1 spread.} MinerU's Table~F1 ranges from
	\textbf{0.000} on scanned/OCR documents (no embedded text layer) to
	0.106 on basic forms and \textbf{0.633} on table-heavy documents;
	Docling's range is $0.000$--$0.462$ over the same axis.
	
	\subsection{Experiment 2: QA accuracy with frontier LLMs}
	\label{sec:benchmark:qa}
	
	We evaluate 14 models across seven families on 505 unique questions
	from the reference corpus of \textbf{9,798 QA records}, with two inputs:
	\emph{ground-truth Markdown} from the structured IR,
	which bypasses PDF extraction but represents figures only textually;
	and the \emph{final rendered PDF}, which tests the document-to-answer
	pipeline end to end. Each model receives the document and a question.
	
	Four judges score answers against reference assertions:
	GPT-5.4-nano, GPT-5-mini, GPT-5.6-Luna, and DeepSeek-R1. Each assigns
	\textsc{pass}, \textsc{partial}, or \textsc{fail}.
	Figure~\ref{fig:qa_leaderboard} retains the original per-judge accuracy,
	$(\text{PASS} + 0.5\cdot\text{PARTIAL}) / n_\text{answered}$,
	where $n_\text{answered}$ excludes API errors and rate-limited skips.
	Claude PDF scores instead use strict \textsc{pass} accuracy on all
	505 questions per model. Bars report the arithmetic mean and population
	SD across available judges (four, or three for Claude PDF), without
	imputation. SD measures judge sensitivity, not sampling uncertainty
	or human agreement.
	
	DeepSeek-V3.2 and Llama-3.3-70B retain partial coverage after retries.
	Scores are conditional on answered questions; coverage varies across models and inputs.
	Comparisons are descriptive, not controlled input-format effects.
	
	\textbf{Ground-truth Markdown.}
	Across 14 models, judge-averaged means range from 36.0\%
	(Llama-3.3-70B) to 55.4\% (Claude Opus 5.5), followed by
	Claude Sonnet 5.5 at 54.8\%. The Claude models' SDs are 1.6 and
	1.9 percentage points, respectively.
	
	\textbf{End-to-end PDF evaluation.}
	Across the 14 models, reported PDF means
	range from 29.3\% (Llama-3.3-70B) to 56.8\% (GPT-5.5);
	12 models have lower means than with Markdown. In the original
	partial-credit runs, DeepSeek-V3.2 decreases by 17.6 points and
	GPT-5.5 increases by 5.4. Claude PDF means are 51.9\% for Opus 5.5
	(SD 0.4 points) and 48.8\% for Sonnet 5.5 (SD 0.6 points).
	Scoring and coverage differences preclude direct rankings across protocols
	or matched input-effect estimates; smaller SDs do not establish greater reliability.

	In Table~\ref{tab:qa_breakdown}, pass rates use deduplicated, matched
	questions within each model under GPT-5.4-nano (5{,}736 pairs, 505 unique
	questions). Mean pass rates give each available model equal weight;
	they differ from the universal failure rates in Figure~\ref{fig:qa_failures}.
	
	\begin{table}[t]
		\caption{Strict pass rates (\%) for the 14-model cohort under
			GPT-5.4-nano (MD: Markdown), using model-specific matched questions.
			Means give each available model equal weight.}
		\label{tab:qa_breakdown}
		\centering
		\small
		\setlength{\tabcolsep}{3pt}
		\resizebox{\linewidth}{!}{%
		\begin{tabular}{lcccc@{\quad}lcc}
			\toprule
			\multicolumn{5}{c}{\textbf{Element type}} & \multicolumn{3}{c}{\textbf{Document category}} \\
			\cmidrule(lr){1-5} \cmidrule(lr){6-8}
			& \multicolumn{2}{c}{\textbf{Best pass (\%)}} & \multicolumn{2}{c}{\textbf{Mean pass (\%)}} & & \multicolumn{2}{c}{\textbf{Mean pass (\%)}} \\
			\cmidrule(lr){2-3} \cmidrule(lr){4-5} \cmidrule(lr){7-8}
			\textbf{Type} & \textbf{MD} & \textbf{PDF} & \textbf{MD} & \textbf{PDF} & \textbf{Category} & \textbf{MD} & \textbf{PDF} \\
			\midrule
			Text block & 100.0 (11-model tie) & 95.5 (GPT-5.5)
			& 98.3 & 91.1 & Tables & \textbf{88.5} & \textbf{77.0} \\
			Annotation & \shortstack{100.0 (DeepSeek-V3.2)}
			& \shortstack{12.5 (GPT-5.5)}
			& 33.2 & 6.3 & Supply Chain & 80.9 & 73.6 \\
			Table & 91.2 (Kimi-K2.5) & 81.3 (GPT-5.5)
			& 84.6 & 69.8 & Forms & 52.7 & 44.5 \\
			Form & 76.7 (Kimi-K2.6) & 56.7 (Kimi-K2.6)
			& 56.8 & 40.7 & Other & 47.9 & 42.9 \\
			Figure / Image & \textbf{16.9} (GPT-5.3-chat) & \textbf{48.0} (GPT-5.5)
			& 8.4 & 20.8 & Mixed (Recipe) & 35.7 & 26.7 \\
			& & & & & Visual / Infographic & \textbf{33.9} & \textbf{33.6} \\
			\bottomrule
		\end{tabular}%
		}
	\end{table}
	
	\textbf{Element-type and category breakdowns.}
	Best-model figure accuracy is 16.9\% with Markdown (GPT-5.3-chat)
	and 48.0\% with PDF (GPT-5.5). Perfect Markdown annotation scores
	have only one or two matched questions. Table-heavy means are
	88.5\%/77.0\% (Markdown/PDF), versus 33.9\%/33.6\% for visual/infographic
	documents. Universal failure rates are 71.8\%/25.5\% for figures
	and 39.1\%/73.9\% for annotations (Markdown/PDF;
	Figure~\ref{fig:qa_failures}).
	
	% \subsection{Cross-experiment findings}
	% \label{sec:benchmark:discussion}
	
	% \textbf{The extraction--reasoning gap.} Even with ground-truth content,
	% the best model reaches only 57.3\%. The best parser (MinerU) recovers
	% only 65.3\% of structure averaged across seven metrics, with Table~F1
	% capped at $0.366$. End-to-end runs that feed parser output to LLMs
	% degrade QA accuracy beyond either stage in isolation; the
	% decomposition --- which \system{} uniquely supports because both raw
	% PDFs and structured ground truth ship together --- is essential for
	% diagnosing where production failures originate.
	% \textbf{Visual content is the universal bottleneck.} Both experiments
	% converge on the same conclusion: in parsing, Image~F1 caps at $0.585$
	% (MinerU) and scanned documents defeat every parser
	% (Table~F1 $=0.000$); in QA, figures cap at 16.4\% best-case and
	% visual/infographic documents average 33.9\% even with perfect textual
	% extraction.
	% \textbf{The knobs are real.} Recipe-driven slices produce a 92\%
	% (tables) $\to$ 79\% (supply chain) $\to$ 57\% (forms) $\to$ 39\%
	% (mixed-recipe) $\to$ 34\% (visual/infographic) gradient on QA;
	% parsing varies from $0.633$ Table~F1 (table-heavy) to $0.000$
	% (scanned/OCR). When today's leaderboard saturates, dialling the knobs
	% reopens the separation gap without rebuilding the framework.
	\section{Conclusion}
	\label{sec:conclusion}
	
	We presented \system{}, a generator that turns enterprise PDF QA
	evaluation from a collection problem into a sampling problem. The
	document IR factorises each document into five independent, seedable
	axes; the content-first pipeline rules out QA hallucination by
	construction because every assertion is derived from the same structured
	record that populated the artifact; and a 10{,}000-template library
	distilled from 201{,}834 real enterprise pages, paired with a 15-stage
	physical degradation model, provides enterprise-inspired layouts and
	scan effects. The reference
	snapshot --- 100 documents, 2{,}451 pages, 9{,}798 QA records across 41
	enterprise domains --- drives all three evaluation axes on a single
	artifact: document QA across 14 frontier LLMs, parser fidelity across
	four representative parsers, and intrinsic dataset quality via Vendi
	Score, an enterprise classifier, and a cross-generator realism test.
	Across 14 models, the highest reported mean QA accuracies are 55.4\%
	(Markdown) and 56.8\% (PDF); Claude PDF uses strict \textsc{pass}.
	MinerU averages 65.3\% structural recovery over seven metrics
	(Table~F1 ceiling $0.366$). Matched single-judge Markdown figure QA
	peaks at 16.9\%, with textual descriptions proxying visual evidence.
	
	\paragraph{Limitations.}
	The current corpus is English-only; multilingual topics and
	right-to-left layouts are supported by the IR but not yet instantiated.
	Scan realism is applied as a post-processing pass rather than from a
	physical scanner, which may not capture every acquisition artefact. The
	template library is distilled from publicly available enterprise
	datasets, which may not fully cover proprietary visual conventions in
	regulated industries. Our realism test measures cross-generator
	transfer of one detector, not indistinguishability from real pages
	or human judgments of authenticity. Across-judge SD quantifies sensitivity to judge
	choice, not human agreement or question-level uncertainty.
	Differences in scoring and question coverage limit
	cross-model and cross-input comparisons; human validation and
	matched-coverage evaluation remain necessary.
	
	% \paragraph{Release.}
	% We release the generator code, the reference corpus
	% $(\eta, \text{IR})$, and the evaluation harness so any team can
	% regenerate the snapshot, dial up a harder one, or instantiate a new
	% domain without forking the framework.
	
	% -----------------------------------------------------------------------
	\clearpage
	\begin{ack}
		This work was conducted at Microsoft. No additional funding was received.
		Other than the Microsoft employment disclosed in the author information,
		the authors declare no other relevant financial or competing interests.
	\end{ack}
	
	% -----------------------------------------------------------------------
	\bibliographystyle{plainnat}
	\bibliography{references}
	
	\clearpage
	\appendix
	\section{Appendix: Generation pipeline: step-by-step walkthrough}
	\label{app:pipeline}
	
	This appendix walks through the end-to-end \system{} pipeline on a
	single reference document --- \texttt{doc\_0000\_s1036976703}, a
	16-page strategic-plan PDF generated with topic
	\texttt{strategic\_plan\_three\_year} and recipe
	\texttt{mixed\_document}. The walkthrough makes the IR-driven
	pipeline concrete: starting from one integer seed and one IR
	configuration, the generator deterministically produces the structured
	record, the rendered PDF artifacts, and the grounded QA pairs that the
	benchmark ships.
	
	\subsection{Stage 1: Seed and IR}
	\label{app:pipeline:seed}
	
	The pipeline starts from a single integer seed
	$\eta = 1{,}036{,}976{,}703$ and an IR configuration
	$\omega = (\tau, \mathbf{A}, \mathbf{c}, P, \boldsymbol{\pi})$:
	\emph{topic} $\tau = $ \texttt{strategic\_plan\_three\_year},
	\emph{artifact mix} $\mathbf{A} = \{\text{tables}{:}5, \text{figures}{:}4,
	\text{text sections}{:}2, \text{forms}{:}3, \text{annotations}{:}2\}$
	drawn from the \texttt{mixed\_document} recipe,
	\emph{visual style} $\mathbf{c} = $ a CLIP-retrieved enterprise
	template, \emph{page budget} $P = 15$, and \emph{degradation profile}
	$\boldsymbol{\pi}$ at the \texttt{clean} tier (no scan noise applied
	in this example).
	
	\subsection{Stage 2: Structured-record synthesis}
	\label{app:pipeline:record}
	
	A topic-conditioned generator produces a structured manifest containing
	the document title, narrative theme, section headings, key facts, and
	artifact briefs. Every artifact is materialised as a typed record with
	all values (table cells, chart series, form fields, annotation targets)
	present \emph{before} any rendering happens. The manifest for this
	document declares 5 tables, 4 figures, 2 text sections, 3 forms, and
	2 page-level annotations; each is assigned a stable \texttt{Artifact\_ID}
	(e.g.\ \texttt{img\_0004\_9f39bcf8} for the EBITDA-margin chart) that
	later anchors QA references.
	
	\subsection{Stage 3: Artifact rendering}
	\label{app:pipeline:render}
	
\begin{figure}[t]
		\centering
		
		\includegraphics[width=\linewidth]{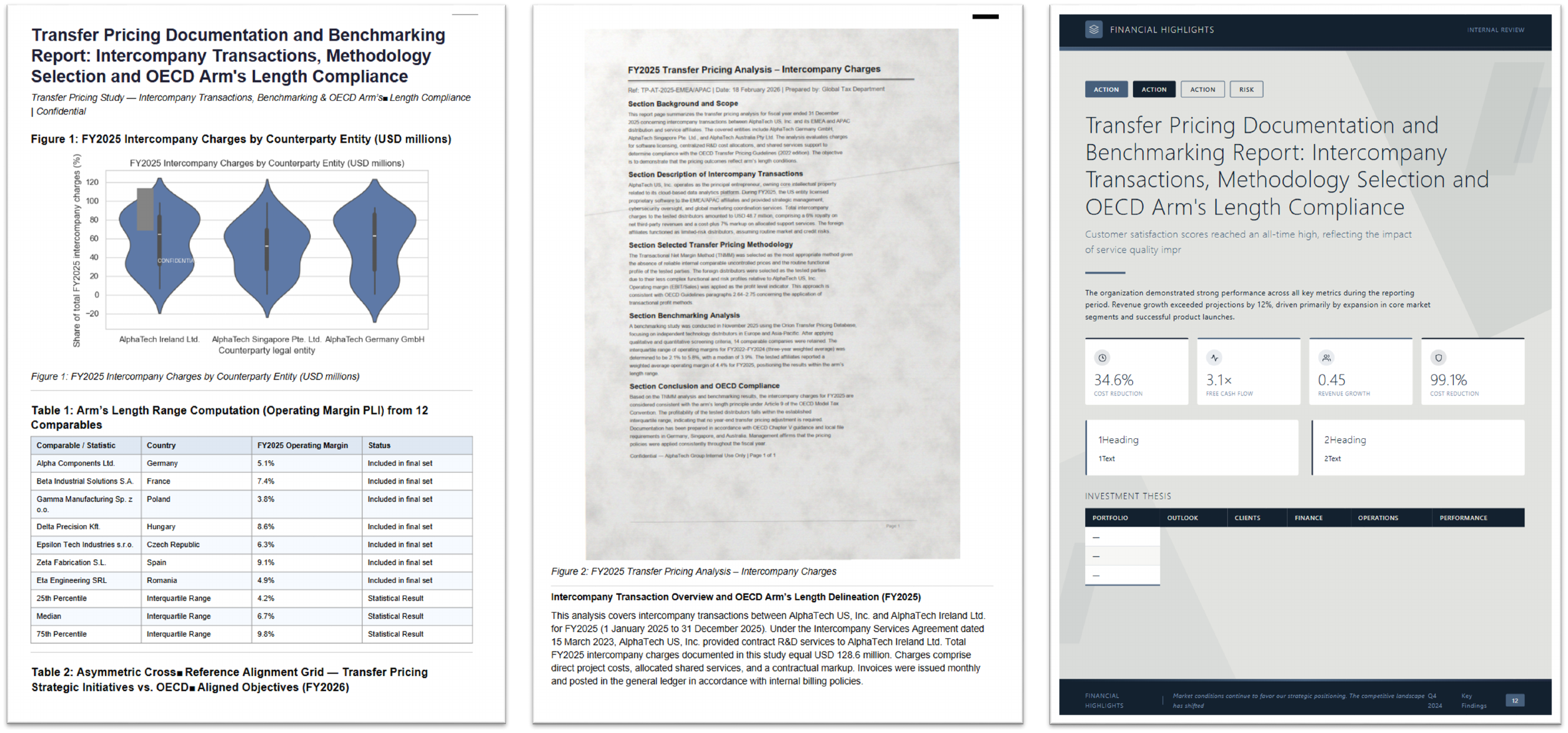}
		
		\caption{Composed multi-page PDF (16 pages, mixed artifacts).}
		\label{fig:appendix_pages}
		
	\end{figure}

\begin{figure}[t]
		\centering
		\includegraphics[width=\linewidth]{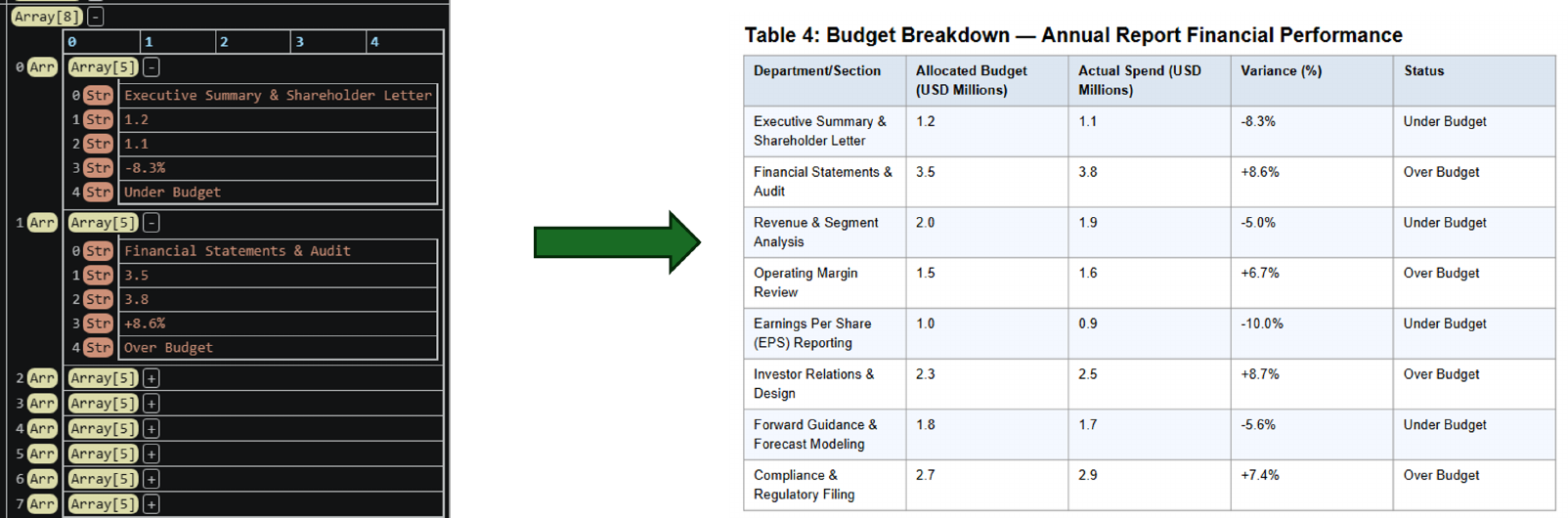}
		\caption{Rendered table artifact (multi-row header, merged cells).}
		\label{fig:appendix_table}
	\end{figure}

\begin{figure}[t]
		\centering
		
		\includegraphics[width=\linewidth]{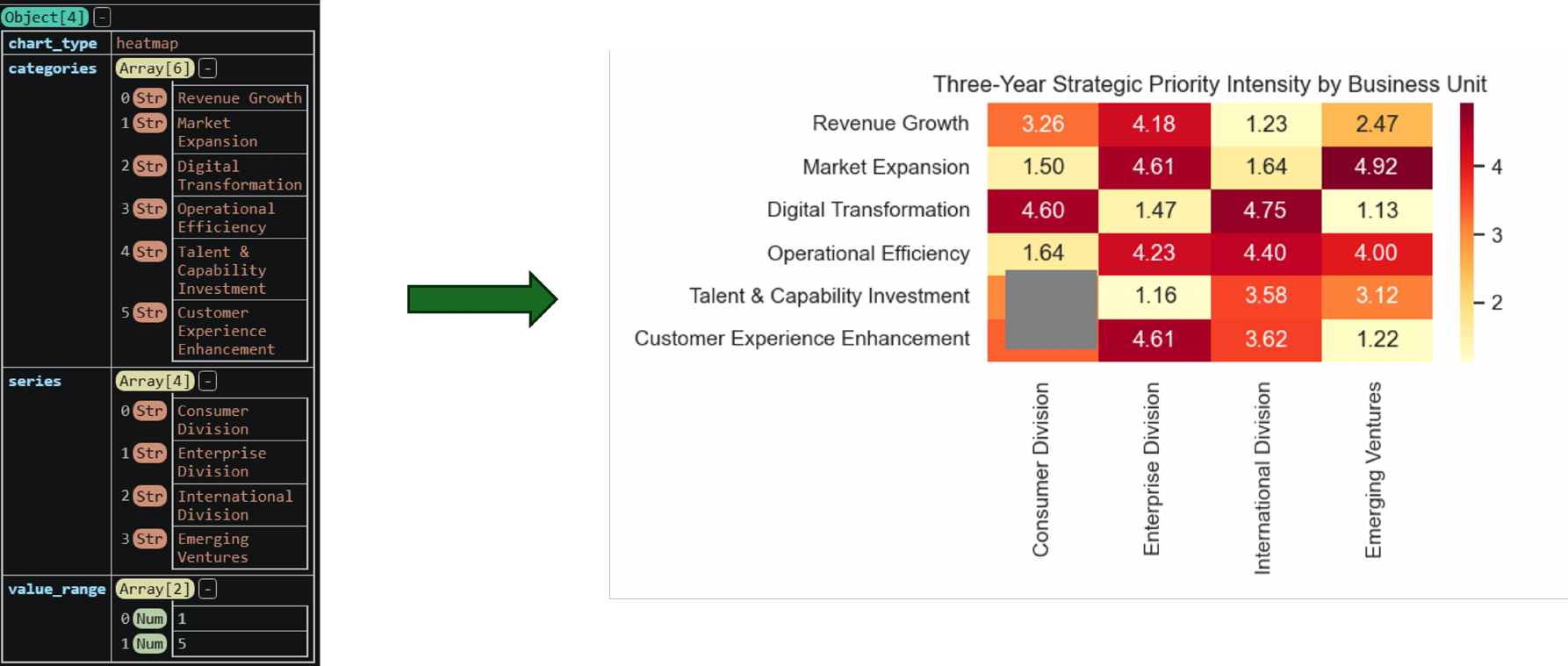}
		
		\caption{Rendered chart artifact (financial trend).}
		\label{fig:appendix_image}
	\end{figure}

	Each typed record is rendered into a self-contained image asset by a
	type-specific renderer: matplotlib for charts, an HTML$\to$PDF table
	engine for table images, an HTML form renderer for fillable / checklist
	/ button forms, and a synthetic-scan pipeline for scanned subtypes.
	Figures~\ref{fig:appendix_pages}, \ref{fig:appendix_table}, and \ref{fig:appendix_image} show three representative
	artifacts produced for this document.
	
	\begin{table}[ht]
		\caption{Sample QA pairs from \texttt{doc\_0000\_s1036976703.json}.
			Each row pairs a query (left) with its \texttt{expected} assertion
			(right); the element type identifies the artifact category that the
			question references in the structured manifest.}
		\label{tab:appendix_qa}
		\centering
		\footnotesize
		\renewcommand{\arraystretch}{1.15}
		\begin{tabular}{p{0.10\linewidth} p{0.45\linewidth} p{0.35\linewidth}}
			\toprule
			\textbf{Type} & \textbf{Query} & \textbf{Expected assertion} \\
			\midrule
			figure & In the chart titled ``Operating leverage plan: EBITDA margin improvement from FY2025 to FY2028'', what does the Y-axis represent? & The response must state EBITDA margin (\%). \\
			figure & In the same chart, what is the value range shown? & The response must state $[10, 20]$. \\
			figure & In the same chart, what is the overall trend of the data? & The response must state \emph{increasing}. \\
			form   & What number of buttons appears in the `3-Year Plan Actions'? & The response must state `5'. \\
			form   & On the `Three-Year Corporate Strategic Plan Submission Form', what form number is shown? & The response must state `STRAT-PLN-2026-2028'. \\
			table  & In ``Table 1: Project Milestone Tracker'', what is the Budget Allocation (USD Millions) for milestone M3? & The response must state the value declared in the table record. \\
			table  & In ``Strategic Initiative-to-Objective Alignment Grid (FY2026--FY2028)'', what are the three main objective columns listed in the top header row? & The response must list the three objective categories declared as column groups. \\
			annotation & What text is marked with a coloured highlight in Table 4? & The response must state the highlighted span recorded in the annotation. \\
			\bottomrule
		\end{tabular}
	\end{table}

	\subsection{Stage 4: Page composition}
	\label{app:pipeline:compose}
	
	Rendered artifacts are placed onto pages by a layout engine that
	follows the CLIP-retrieved template's grid, headers, footers, and
	brand bars. The composer respects the page budget $P$, handles
	multi-page tables with continuation headers, and inserts text sections
	between artifacts. The result is a publication-quality PDF
	(\texttt{doc\_0000\_s1036976703.pdf}, 16 pages) plus a Markdown
	rendering of the same content.
	
	\subsection{Stage 5: Optional degradation}
	\label{app:pipeline:degrade}
	
	When $\boldsymbol{\pi}$ specifies a non-clean tier, the rendered PDF is
	passed through the 15-stage physical-degradation model
	(\S\ref{sec:approach:knobs}): scan blur, JPEG quantisation, perspective
	warp, marginal cropping, ink bleed, dust speckle, page rotation, etc.
	The reference document in this walkthrough uses the \texttt{clean} tier
	and skips this stage; the same generator with
	$\boldsymbol{\pi}=\texttt{photocopy}$ would produce a
	visually-degraded variant of the identical structured record.
	
	\newpage
	\subsection{Stage 6: QA generation from the manifest}
	\label{app:pipeline:qa}
	
	QA pairs are derived directly from the structured manifest --- never
	from the rendered image. For each artifact, a question-template bank
	emits queries that probe its declared values; the answer assertion is
	copied verbatim from the same record that drove rendering, which
	eliminates the label-hallucination risk of post-hoc image inspection
	(\S\ref{sec:approach}). Each question carries an \texttt{Artifact\_ID}
	reference that anchors it to the producing artifact, and one or more
	\texttt{assertions} whose \texttt{level} marks them as
	\texttt{expected} (must appear in a passing answer). The 16-page
	reference document yields 65 QA pairs spanning the five element types.
	Table~\ref{tab:appendix_qa} shows eight representative samples drawn
	verbatim from the manifest.
	
\end{document}